\documentclass{article}

\usepackage{microtype}
\usepackage{graphicx}
\usepackage{subcaption}
\usepackage{booktabs}
\usepackage[table]{xcolor}
\usepackage{tikz}
\usepackage[backref=page]{hyperref}
\usepackage{enumitem}
\setlist{nosep, leftmargin=*}

\usepackage[preprint]{paperstyle}   %

\usepackage{amsmath}
\usepackage{amssymb}
\usepackage{mathtools}
\usepackage{amsthm}
\usepackage[capitalize,noabbrev]{cleveref}

\theoremstyle{plain}
\newtheorem{theorem}{Theorem}[section]
\newtheorem{proposition}[theorem]{Proposition}

\newtheorem{corollary}[theorem]{Corollary}
\theoremstyle{definition}

\theoremstyle{remark}

\definecolor{sqg}{HTML}{009E73}\definecolor{sqa}{HTML}{F0E442}\definecolor{sqs}{HTML}{D55E00}\definecolor{sqi}{HTML}{444444}   %
\newcommand{\sqbox}[1]{\tikz[baseline=0pt]\fill[#1] (0,0) rectangle (4.5pt,4.5pt);}
\newcommand{\sqg}{\sqbox{sqg}}\newcommand{\sqa}{\sqbox{sqa}}\newcommand{\sqs}{\sqbox{sqs}}\newcommand{\sqi}{\sqbox{sqi}}
\newcommand{\sqo}{\tikz[baseline=0pt]\draw[gray, line width=0.5pt] (0.25pt,0.25pt) rectangle (4.25pt,4.25pt);}
\makeatletter
\newcommand{\sqrow}[1]{\@tfor\c:=#1\do{\csname sq\c\endcsname\hspace{1pt}}}
\makeatother
\newcommand{\res}[2]{\begin{tabular}[c]{@{}c@{}}#1\\[-1pt]\sqrow{#2}\end{tabular}}
\newcommand{\resl}[2]{\makebox[1.3em][r]{#1}\hspace{3pt}\sqrow{#2}}   %

\pptitlerunning{Unified Adversarial Discovery of Discrete and Continuous Symmetries}

\usepackage{placeins,float} %
\begin{document}

\twocolumn[
  \pptitle{Unified Adversarial Discovery of Discrete and Continuous Symmetries}

  \ppsetsymbol{equal}{*}

  \begin{ppauthorlist}
    \ppauthor{Nikhil Khatri}{a}
    \ppauthor{Jules Desai}{b}
    \ppauthor{Vincent Wang-Maścianica}{b}
    \ppauthor{Stefan Zohren}{a}
  \end{ppauthorlist}

  \ppaffiliation{a}{Machine Learning Research Group, University of Oxford, United Kingdom}
  \ppaffiliation{b}{Human Centered AI Lab, Department of Philosophy, University of Oxford, United Kingdom}
  \ppcorrespondingauthor{Nikhil Khatri}{nikhil@robots.ox.ac.uk}

  \ppkeywords{Symmetry Discovery, Lie Groups, Generative Adversarial Networks}

  \vskip 0.3in
  {\begin{center}
    \includegraphics[width=\textwidth]{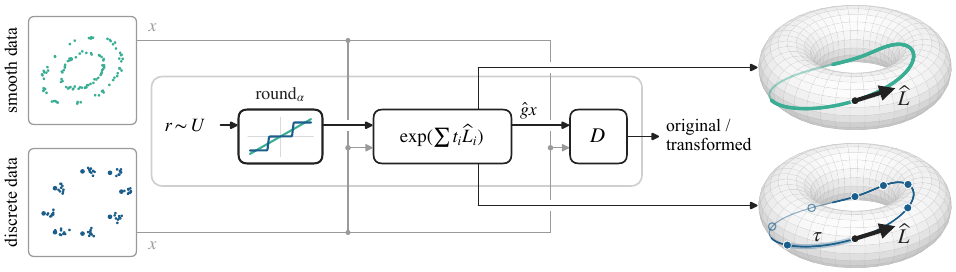}
    \captionof{figure}{A single adversarial pipeline identifies both continuous and discrete symmetries from data. A learned soft quantiser sets the coefficients of Lie algebra generators, with its sharpness deciding the regime.}
    \label{fig:hero}
  \end{center}}
  \vskip 0.2in
]

\printAffiliationsAndNotice{}

\begin{abstract}
Knowing the symmetries of data enables the creation of machine learning models with stronger inductive biases, better sample efficiency, and improved generalisation. But often, little is known about them a priori (their group structure and whether they are continuous or discrete). Such symmetries must, therefore, be discovered from data directly. Existing discovery methods, adversarial or generative, require the symmetry regime to be specified in advance, or require some user-provided hypothesis group. We introduce a single adversarial framework that discovers the Lie algebra generators of both discrete and continuous symmetries without any priors on the regime. Our method parameterises generator coefficients with a learned soft quantiser, where step size and sharpness can adapt smoothly between the discrete and continuous cases. We show that a purely adversarial objective cannot distinguish the true symmetry group from any of its subgroups. We resolve this with a discriminator-gated push term that moves training away from the identity, switching off once a symmetry is accepted. Our method recovers cyclic and continuous rotation groups and the Lorentz group, on point clouds, particle physics data and rotated images, and produces invariant classifiers on rotated MNIST that outperform existing symmetry discovery methods.
\end{abstract}

\section{Introduction}
\label{sec:intro}

Machine learning models with the right inductive bias for a data domain learn more efficiently and generalise better. A well-structured form of inductive bias is symmetry: invariance or equivariance under the action of a group. Group symmetries are mathematically easy to characterise, and are ubiquitous in real-world data. Many successful architectures owe their success to respecting the symmetries of their domain: convolutional networks are equivariant to 2D translations of an image \citep{lecun1998gradient}, graph neural networks to permutations of the nodes of a graph \citep{kipf2017semi,gilmer2017neural}, and the gating mechanism of LSTMs \citep{hochreiter1997long} can be derived from invariance to time warping \citep{tallec2018can}. The field of geometric deep learning \citep{bronstein2021geometric} is concerned with the study and design of machine learning models which respect the symmetries of their domains.

The advantages of equivariant architectures depend on prior knowledge of the symmetry of the domain. In several application domains, the symmetry is not known, and must be discovered from the data. One common approach is to use adversarial methods, where a generator proposes candidate symmetry-preserving transformations of the data, and a discriminator tries to tell apart transformed data from the original data \citep{desai2022symmetry,yang2023liegan,yang2024latent}. Non-adversarial methods learn a distribution over a hypothesis group given by the user \citep{benton2020learning,allingham2024generative,chen2025lieflow}.

Existing symmetry discovery methods all rely on some priors on the symmetry. Adversarial methods like LieGAN need to be told a priori whether the group is discrete or continuous. Other methods require some hypothesis group, of which a subgroup is identified. Depending on the data domain, knowledge of whether the group is discrete or continuous may not be available, and in some domains, may be the central question of interest. In condensed matter physics, for example, systems whose microscopic symmetry is discrete can behave as if it were continuous on large scales, and identifying when this happens is a long-standing problem \citep{lou2007emergence,senthil2004deconfined}.

Adversarial discovery has a second problem. The adversarial loss is equally minimised by the true symmetry group and by each of its subgroups, including the identity (\cref{prop:tie}). Training can therefore settle on a subgroup, or collapse to the identity.

In this work, we improve upon existing adversarial symmetry discovery techniques in two ways. We present a single adversarial method that can discover both discrete and continuous symmetries without priors on either, and we propose a modified loss function which accounts for the spurious adversarial minima. Our method parameterises the coefficients of the generators of a Lie algebra with a learned quantiser, whose sharpness lets the sampled transformations range from a discrete set to a continuous one. We motivate and propose a gated push term in the loss function, which moves the generator away from the identity, and switches off as the discriminator accepts the transformed data, so that training stops at the full group rather than overshooting to a suboptimal solution.

With our method and no prior on the kind of symmetry, we recover cyclic and continuous rotation groups and the Lorentz group, on point clouds, particle physics data and rotated images. Baselines that are given the wrong regime, or a large hypothesis group, collapse to the identity or find a larger group than the true one. The symmetries we discover also produce the most accurate invariant classifiers on rotated MNIST.

Our contributions are:
\begin{itemize}
  \item We propose a method to discover the generators of a symmetry group from data that learns whether the group is discrete or continuous, with no prior on either.
  \item We show that the adversarial loss is equally minimised by every subgroup of the true underlying group, including the identity, and introduce a gated push that steers training to the full group.
  \item We show on point clouds and image datasets that our method recovers cyclic, continuous rotation and Lorentz symmetries with a single parameterisation.
  \item We show that the learned generators improve downstream classification accuracy on rotated versions of MNIST, through augmentation and group averaging.
\end{itemize}

\section{Background}
\label{sec:background}

\subsection{Groups and Lie Groups}
A group is a set $G$ with an associative binary operation, written $gh$, an identity element $I$, and an inverse $g^{-1}$ for every element $g$. A group can act on a set $X$ by transforming its elements, with each $g \in G$ mapping a point $x \in X$ to $g \cdot x$. When $X$ is the vector space $\mathbb{R}^d$ and each of these maps is linear, the action is given by a \emph{representation} $\rho: G \to \mathrm{GL}(d)$, which assigns an invertible matrix to every group element, and we write $gx := \rho(g)x$.

A \emph{Lie group} is a group that is also a smooth manifold, such as $SO(n)$. Its elements are generated by matrix exponentials
\begin{align}
  g = \exp\left(\sum_{i=1}^{k} t_i L_i\right), \qquad t \in \mathbb{R}^k,
  \label{eq:liegen}
\end{align}
where the $L_i \in \mathbb{R}^{d \times d}$ are \emph{generators} of the Lie group. Every element of a connected Lie group is a product of such exponentials.

\subsection{Symmetry Discovery}

We consider data $x \in \mathbb{R}^d$ drawn from an unknown distribution $p$. A matrix $g \in \mathrm{GL}(d)$ is a \emph{symmetry} of the data if it maps samples to samples from the same distribution, that is, $gx \overset{d}{=} x$ for $x \sim p$, where $\overset{d}{=}$ denotes like distribution \citep{chen2025lieflow}. The symmetries of $p$ form a group $G \subseteq \mathrm{GL}(d)$. For labelled data, $G$ may also act on the label through a separate representation, such that $(gx, \rho_Y(g)\,y) \overset{d}{=} (x, y)$. We restrict our experiments to invariances, where $\rho_Y(g) = I$. The goal of symmetry discovery is to recover $G$ from samples of $p$. We write $\hat g$ and $\widehat L$ for the transformations and generators proposed by a model, to distinguish them from elements of the true group $G$.

Adversarial symmetry discovery, introduced by \citet{desai2022symmetry} and extended to Lie groups by \citet{yang2023liegan}, applies the generative adversarial network (GAN) framework \citep{goodfellow2014generative} to this task. A generator proposes a distribution $\mu$ over group elements, and a discriminator $D: \mathbb{R}^d \to$ $(0, 1)$ gives the probability that its input is real. The discriminator attempts to tell apart transformed samples $\hat g x$, with $\hat g \sim \mu$, from native samples $x \sim p$. The adversarial objective, minimised over $\mu$ and maximised over $D$, is
\begin{equation}
  V(\mu, D) = \operatorname*{\mathbb{E}}_{x \sim p}\log D(x)
  + \operatorname*{\mathbb{E}}_{\substack{x \sim p\\ \hat g \sim \mu}}\log\left(1 - D(\hat g x)\right).
  \label{eq:advloss}
\end{equation}

\section{Related Work}
\label{sec:related}
\paragraph{Adversarial symmetry discovery.} SymmetryGAN \citep{desai2022symmetry} directly learns individual symmetry transformations (group elements), with the adversarial objective in \cref{eq:advloss}. LieGAN \citep{yang2023liegan} instead learns a basis of the Lie algebra and samples generator coefficients from a fixed prior law: Gaussian for continuous groups, or integer multiples on a grid for discrete ones. The user must therefore specify the symmetry regime in advance. LaLiGAN \citep{yang2024latent} extends this idea to nonlinear symmetries, in the latent space of a learned autoencoder. Both LieGAN and LaLiGAN guard against their generators collapsing to the identity by adding an explicit regulariser term to the adversarial objective. As we argue in \cref{sec:method}, however, such an ungated regulariser can push the generator past the step that generates the full group (the minimal symmetric step), resulting in only partial coverage of the true group.

\paragraph{Distributions over a given group.} A complementary line of work learns a distribution over a hypothesis group specified by the user, rather than discovering generators completely from scratch. Augerino \citep{benton2020learning} learns the bounds of a uniform distribution over augmentations; SGM \citep{allingham2024generative} learns a generative model over candidate transformations in data; LieFlow \citep{chen2025lieflow} uses flow matching on a connected hypothesis group to recover discrete subgroups as well as continuous ones. These methods require the hypothesis group a priori, and return distributions over transformations rather than Lie algebra generators. In our experiments, SGM and LieFlow often spread probability mass over the ambient hypothesis group, rather than concentrating on discrete subgroup symmetries. Other methods that target partial or discrete symmetries likewise fix the symmetry type in advance, per axis or per model variant \citep{romero2022learning,santosescriche2025lieaugmenter}.

\paragraph{Differentiable Quantisation.} Soft relaxations of rounding are often used in network quantisation and compression methods \citep{agustsson2017softtohard,louizos2019relaxed}. These methods sometimes include a learned step \citep{esser2020learned} or a learned sharpness \citep{gong2019differentiable}. In those settings, soft rounding functions purely as a differentiable surrogate method in order to achieve a discrete target. We use the soft rounding of \citet{agustsson2020universally} with step size and sharpness both learned, but instead repurpose the sharpness as an adaptive mechanism that selects between the discrete and continuous symmetry regimes. This, to our knowledge, has not yet been explored.

\section{Method}
\label{sec:method}
We propose an adversarial method to discover the generators of symmetries of a given dataset, without needing priors on the discreteness of the group. Our generators are parameterised according to the standard form used in adversarial discovery of Lie groups \citep{yang2023liegan},
\begin{equation}
  \hat g = \exp\left(\sum_{i=1}^{C} t_i \widehat L_i\right)
  \label{eq:generator}
\end{equation}
with $C$ channels and learned generators $\widehat L_i$. We differ from prior work in our parameterisation of the coefficients $t_i$.

\subsection{Quantised Lie Algebra Coefficients}
\begin{figure}[H]
  \centering
  \includegraphics[width=\columnwidth]{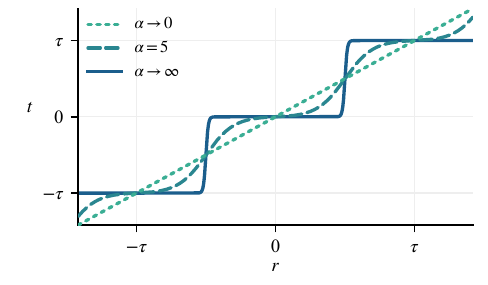}
  \caption{The output $t = \tau\, \mathrm{round}_\alpha(r / \tau)$ against $r$ for three sharpnesses $\alpha$. Levels are spaced by the step $\tau$.}
  \label{fig:quantiser}
\end{figure}

\begin{figure}[H]
  \centering
  \includegraphics[width=\columnwidth]{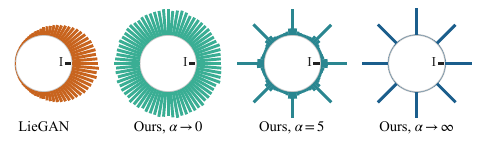}
  \caption{Histograms of sampled rotation angles, drawn as bars around the circle. LieGAN's coefficients are drawn from a Gaussian centred at the identity. With the quantiser the angles are uniform for small $\alpha$ and concentrate on the eight elements of $C_8$ for large $\alpha$.}
  \label{fig:samples}
\end{figure}

We sample coefficients of the generators by passing a uniform draw through a learned quantiser,
\begin{equation}
  t_i = \tau_i\, \mathrm{round}_{\alpha_i}\!\left(\frac{r_i}{\tau_i}\right), \qquad
  r_i \sim \mathcal{U}[-M, M].
  \label{eq:quantiser}
\end{equation}
We use a parameterised version of the soft rounding of \citet{agustsson2020universally}.
\begin{equation}
  \mathrm{round}_\alpha(u) = \bar u + \frac{\tanh\left(\alpha(u - \bar u)\right)}{2\tanh(\alpha/2)}, \qquad
  \bar u = \lfloor u \rfloor + \tfrac12 .
  \label{eq:softround}
\end{equation}
The step size $\tau_i$ and a sharpness parameter $\alpha_i$ are learned independently per channel. The sharpness $\alpha_i$ moves each generator smoothly between two limits,
\begin{align}
  \alpha_i \to 0: &\quad t_i \sim \mathcal{U}[-M, M], \label{eq:cont}\\
  \alpha_i \to \infty: &\quad t_i \sim \mathcal{U}\{k\tau_i : k \in \mathbb{Z},\ |k\tau_i| \le M\}. \label{eq:disc}
\end{align}
As $\alpha_i \to 0$ the soft rounding tends to the identity, so $t_i = r_i$ and the group is continuous (\ref{eq:cont}). As $\alpha_i \to \infty$ it tends to hard rounding, so $t_i$ takes only multiples of the step and the group is discrete (\ref{eq:disc}), as shown in \cref{fig:quantiser,fig:samples}.

\begin{figure}[H]
  \centering
  \includegraphics[width=\columnwidth]{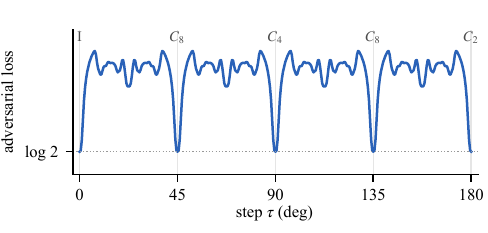}
  \caption{Adversarial loss against the step $\tau$ on Ring-8 ($C_8$), optimal discriminator. Equal minima at the
    identity and at every symmetric step, with a plateau in between.}
  \label{fig:landscape}
\end{figure}

\begin{figure*}[t]
  \centering
  \includegraphics[width=\textwidth]{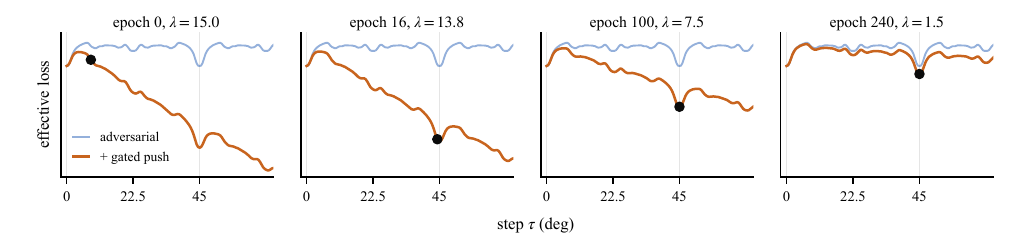}
  \caption{Training with the gated push on the landscape of \cref{fig:landscape} (simulated: Adam on the slope of
    the computed landscape, not a training run). Dot: the step $\tau$. The push tilts the landscape away from the identity; the step stops at the first accepted step, $45^\circ$ ($C_8$), where the gate closes; the tilt then decays to its floor.}
  \label{fig:dynamics}
\end{figure*}

The trainable parameters of our method are the generators $\widehat L_i$, the steps $\tau_i$ and sharpnesses $\alpha_i$, for $i = 1, \dots, C$. Our objective builds on the standard adversarial objective in \cref{eq:advloss}, with some modifications, which we motivate and describe below.

\subsection{Steering towards the full group}
Using the purely adversarial objective, the discriminator sees transformed versions of the data, which are indistinguishable whenever the transformation is a symmetry. The adversarial loss penalises incorrect transformations, but has no mechanism to reward full coverage of the group over partial coverage.

\begin{proposition}[Informal]
  \label[proposition]{prop:tie}
  For every discriminator, the adversarial loss is the same for any distribution over symmetries of the data, including the true group and any of its subgroups.

Formal statement and proof in Appendix~\ref{app:proofs}.
\end{proposition}

Crucially, this is also true of the identity, which is a trivial subgroup for any group $G$. Previous adversarial symmetry discovery methods have added regularisation terms which push against the identity, but leave them susceptible to partial coverage of the true symmetry.

The following observation motivates our treatment of this problem.
\begin{proposition}[Informal]
  \label[proposition]{prop:first}
  Along a fixed generator, the smallest step that is a valid symmetry of the data generates the largest group.

  Formal statement and proof in Appendix~\ref{app:proofs}.
\end{proposition}

In the discrete limit, every sampled transformation is $\exp(\tau \widehat L)$ repeated a whole number of times, so the step decides the order of the discovered group. For example, if the data has $C_8$ symmetry and $\widehat L$ generates rotations, the steps that are symmetries are the multiples of $45^\circ$. A step of $180^\circ$ gives only $C_2$, and $90^\circ$ gives $C_4$, while the smallest, $45^\circ$, generates all of $C_8$. All of these steps are equal minima of the adversarial loss (\cref{fig:landscape}).

\begin{corollary}
  For a fixed generator $\widehat L$ and a discrete symmetry group, the first symmetric step reached as $\tau$ grows from $0$ generates a group containing the group generated by every later symmetric step.
\end{corollary}

While the adversarial loss alone thus cannot distinguish the desired symmetry from its subgroups, this corollary suggests a method to overcome this, with the right initialisation and regularisation techniques. The strategy we employ is to initialise each step near (but not directly at) the identity, and apply a regularisation term to move it away from the identity, and switch it off when we expect a symmetry has been found.

\paragraph{Initialisation.} We initialise each generator's step $\exp(\tau_i \widehat L_i)$ a small distance from the identity, to avoid starting in the trivial minimum. Each $\widehat L_i$ has i.i.d.\ Gaussian entries, rescaled to $\lVert \widehat L_i \rVert_F = 0.1$, and $\tau_i = 0.2M$. The sharpnesses $\alpha_i$ start well into the discrete regime ($\alpha_i = 8$), since in the continuous regime the samples do not depend on $\tau_i$, giving it no gradient. These values are used in all experiments.

\paragraph{Gated push.}
A regulariser against the identity has been used in previous methods \citep{yang2023liegan}. Such a term, even with a decaying weight, risks overshooting the true symmetry. The adversarial loss (for an ideal discriminator) has a narrow minimum at each symmetric step, with a plateau between them (\cref{fig:landscape}). If the push is still strong when the step reaches the first symmetric step, it carries the step size past it to a larger symmetric step, achieving partial coverage. To avoid this, we gate the push, turning it off once the discriminator accepts the transformed data. Our modified loss term for the generator is
\begin{equation}
  \mathcal{L} = -\mathbb{E}\log D(\hat g x) \;-\; \lambda_t\, \gamma\, P \;+\; \beta \sum_{i=1}^{C} \alpha_i ,
  \label{eq:fullloss}
\end{equation}
which combines the adversarial loss, the gated push $\lambda_t \gamma P$, and a weak penalty $\beta$ on the sharpness.

The push $P$ rewards higher displacement of one step, normalised by the native spread of the data, and the gate $\gamma$ is the gap between the discriminator's scores on the original and the transformed data,
\begin{align}
  P &= \frac{1}{C}\sum_{i=1}^{C} \frac{\mathbb{E}\left\lVert \exp(\tau_i \widehat L_i)x - x \right\rVert}{\mathbb{E}\left\lVert x - \bar x \right\rVert}, \label{eq:push}\\
  \gamma &= \tanh\left(\mathrm{relu}\left(\mathbb{E}\log D(x) - \mathbb{E}\log D(\hat g x)\right)\right). \label{eq:gate}
\end{align}
The gate is positive while $D$ rejects the transformed data and zero once it accepts them, and is treated as a constant in the gradient. The push weight $\lambda_t$ decays linearly over training to a small floor (\cref{app:implementation}). \Cref{fig:dynamics} illustrates this on Ring-8. On continuous data the adversarial loss is the same for both regimes (\cref{prop:tie}), and the penalty pushes towards the continuous regime. When using multiple generators, we additionally include a regularisation term $\eta \sum_{i<j} \lvert \cos(\widehat L_i, \widehat L_j) \rvert$ on the Frobenius cosine to encourage diversity between generators \citep{yang2023liegan}.

\section{Experimental Setup}
\label{sec:setup}

\subsection{Datasets}
We evaluate symmetry discovery methods on multiple datasets covering discrete and continuous symmetries across point and image data.

\paragraph{Point sets.}
We use nine point datasets, including three with discrete symmetries and six with continuous symmetries. Ring-8 and Ring-6 are Gaussian-distributed clusters of points evenly spaced on a circle, with symmetry groups $C_8$ and $C_6$ respectively. Grid-5 consists of clusters on a $5 \times 5$ square grid, with symmetry group $C_4$. Gauss-2D is a standard 2D Gaussian, with an $SO(2)$ symmetry about the centre. Ring-$\infty$ spreads points in 2D uniformly around a circle. It uses the same radius and spread as Ring-6 and Ring-8, affording a direct discrete vs. continuous comparison. In addition to these 2D point datasets, we evaluate symmetry discovery methods on Gauss-3D, consisting of a standard Gaussian ball in three dimensions, with each point assigned the label $y = x_3 / \left(1 + \sqrt{x_1^2 + x_2^2}\right)$. The labels are invariant to rotations about $x_3$. It is the continuous counterpart of the discrete rotation tasks of \citet{yang2023liegan}. These datasets additionally have reflection symmetries, which no method based on the exponential map can produce. We restrict to the rotation subgroups as targets (\cref{sec:metrics}).

We additionally use three point datasets from prior symmetry discovery work. Ellipse \citep{desai2022symmetry}, $x \sim \mathcal{N}(0, \mathrm{diag}(1, 2))$, has elliptical level sets. Its symmetry group is $P\,SO(2)\,P^{-1}$ with $P = \mathrm{diag}(1, \sqrt 2)$: rotations conjugated by a stretch that maps circles onto the ellipses.

Sum-5D is the labelled task from \citet[App.~C.3]{yang2023liegan} in which samples are drawn from a 5D unit Gaussian, with label $y = x_1 + x_2 + x_3 + x_4^2 - x_5^2$. Its symmetries are the rotations about $(1, 1, 1)$ in the first three coordinates. Top-Tag \citep{kasieczka2019machine} is a dataset of particle jets, labelled as top quark or background. We use the four-momenta of the two leading constituents of 20,000 jets, so each sample is a pair of points in $\mathbb{R}^4$. Its labels are invariant to the restricted Lorentz group $SO^+(1,3)$. Its Lie algebra has six generators: three rotations and three non-compact boosts.

\paragraph{Images.} Going beyond point cloud data, we evaluate symmetry discovery techniques on augmented versions of the MNIST dataset \citep{lecun1998gradient}.
We create $C_4$, $C_8$ and $SO(2)$ symmetric versions of MNIST by augmenting it with rotated versions of the images. Each digit is rotated by a random multiple of $90^\circ$ ($C_4$, MNIST-4) or $45^\circ$ ($C_8$, MNIST-8), or by a uniform random angle ($SO(2)$, MNIST-$\infty$). The rotations are redrawn for each sampled batch. For our method and LieGAN, $\hat g$ acts on an image through an affine map of its pixel coordinates, with each $\widehat L_i$ a $3 \times 3$ generator on homogeneous coordinates, and the push (\cref{eq:push}) is measured on these coordinates.
Rotating an image resamples it on the pixel grid and induces a blur, which can act as a signal to a discriminator. For both adversarial methods we remove this cue by showing the discriminator real and transformed images through the same fixed random resampling (\cref{app:implementation}).

\subsection{Baselines}
We compare against two previous adversarial symmetry discovery methods: LieGAN \citep{yang2023liegan} and SymmetryGAN \citep{desai2022symmetry}, as well as two non-adversarial methods: LieFlow \citep{chen2025lieflow} and SGM \citep{allingham2024generative}. Each method is run using the code open-sourced by the authors, and a grid search over hyperparameters is run for each method and dataset. We report the best setting for each dataset, chosen by number of successes. Details of the hyperparameters are provided in \cref{app:baselines}. For LieGAN, which requires being told whether the symmetry is discrete or continuous, we report both modes (LieGAN-D and LieGAN-C) for each dataset.

LieFlow and SymmetryGAN are evaluated only on point data, and SGM only on images, as in their papers. LieFlow and SymmetryGAN are also not run on Top-Tag, since SymmetryGAN would need adaptation beyond its published settings, and LieFlow requires a hypothesis group specified in advance, of which none provided contains the Lorentz group.

\subsection{Metrics}
\label{sec:metrics}

\begin{table*}[t]
  \caption{Symmetry discovery results on point datasets. Successes over five seeds ($\varepsilon = 5^\circ$, precision cut 0.8).
    Squares indicate discovery result per seed (\sqg\ $G$/ \sqa\ subgroup/ \sqs\ larger group/ \sqi\ identity/ \sqo\ other).}
  \label{tab:discovery}
  \vskip 0.1in
  \begin{center}
    \begin{small}
      \begin{sc}
        \setlength{\tabcolsep}{4.5pt}
        \begin{tabular}{llccccc}
          \toprule
          Dataset & $G$ & Ours & LieGAN-D & LieGAN-C & LieFlow & SymmetryGAN \\
          \midrule
          Ring-8 & $C_8$ & \resl{\textbf{5/5}}{ggggg} & \resl{1/5}{gssso} & \resl{0/5}{siiii} & \resl{0/5}{sssss} & \resl{4/5}{gggga} \\
          Ring-6 & $C_6$ & \resl{\textbf{4/5}}{ggggi} & \resl{0/5}{ssssi} & \resl{0/5}{iiiii} & \resl{0/5}{sssss} & \resl{\textbf{4/5}}{gggga} \\
          Grid-5 & $C_4$ & \resl{\textbf{5/5}}{ggggg} & \resl{0/5}{sssio} & \resl{0/5}{iiiii} & \resl{0/5}{sssss} & \resl{4/5}{gggga} \\
          \midrule
          Gauss-2D & $SO(2)$ & \resl{\textbf{5/5}}{ggggg} & \resl{0/5}{aoooo} & \resl{\textbf{5/5}}{ggggg} & \resl{0/5}{ooooo} & \resl{2/5}{ggooo} \\
          Ring-$\infty$ & $SO(2)$ & \resl{\textbf{5/5}}{ggggg} & \resl{0/5}{aaooo} & \resl{\textbf{5/5}}{ggggg} & \resl{0/5}{ooooo} & \resl{4/5}{ggggo} \\
          Gauss-3D & $SO(2)$ & \resl{\textbf{5/5}}{ggggg} & \resl{0/5}{aaaoo} & \resl{\textbf{5/5}}{ggggg} & \resl{\textbf{5/5}}{ggggg} & \resl{4/5}{ggggo} \\
          Ellipse & $P\,SO(2)\,P^{-1}$ & \resl{4/5}{ggggo} & \resl{0/5}{ooooo} & \resl{\textbf{5/5}}{ggggg} & \resl{0/5}{ooooo} & \resl{0/5}{ooooo} \\
          Sum-5D & $SO(2)$ & \resl{2/5}{ggooo} & \resl{0/5}{aoooo} & \resl{\textbf{5/5}}{ggggg} & \resl{0/5}{ooooo} & \resl{0/5}{ooooo} \\
          Top-Tag & $SO^+(1,3)$ & \resl{\textbf{5/5}}{ggggg} & \resl{0/5}{aaaao} & \resl{\textbf{5/5}}{ggggg} & -- & -- \\
          \bottomrule
        \end{tabular}
      \end{sc}
    \end{small}
  \end{center}
  \vskip -0.1in
\end{table*}

Since not all methods we compare against produce group generators, we score each method by the distribution of transformations it produces. Every method yields transformations that act linearly on the data's coordinates, represented as matrices sampled from each method. A sample $A$ counts as an element $g$ of a candidate group if $\|A - g\|_F \le \varepsilon$. For data with rotational symmetries, $\varepsilon$ is set to the distance between two rotations $5^\circ$ apart. For the Ellipse and Sum-5D datasets, the same score is used, after a change of basis into the relevant rotation frame. Multiple datasets additionally have reflection symmetries, but these cannot be produced by the exponential map, so the targets are the rotation groups (\cref{sec:setup}). Samples within $\varepsilon$ of a reflection symmetry are set aside before scoring, so that a method is neither rewarded nor penalised for them. This only affects (positively) the score for SymmetryGAN, as all other methods are restricted to orientation-preserving maps (positive determinant). The discovered group is the smallest candidate, among the cyclic groups $C_1, \dots, C_{16}$ and the continuous group, whose precision (the share of samples within $\varepsilon$ of one of its elements) is at least $0.8$. A run succeeds if this is the true group and the samples support each of its elements: each must receive at least a quarter of the mass the normalised Haar measure gives it. For a discrete group of order $K$, each element has measure $1/K$. For a continuous group, we bin its elements into 36 equal buckets, each of measure $1/36$, and require support for each bucket. The Lorentz group in the Top-Tag dataset is not compact, and does not have a normalised Haar measure. A run on this dataset is marked as a success if every $X \in \mathfrak{so}(1,3)$ has cosine similarity at least $0.85$ with some generator in the span $\mathcal{S}$ of the learned generators, under the Frobenius inner product $\frac{\mathrm{tr}(X^\top Y)}{\|X\|_F \|Y\|_F}$.

For all datasets and methods, we report successes over five seeds, and classify failures as discovering a subgroup, a larger group, the identity, or other. In \cref{app:f1} we also plot the F1 scores across a range of $\varepsilon$. For these, precision is the share of samples near a true element, and recall the share of true elements near a sample.

\section{Results}
\label{sec:results}

\subsection{Results on Point Datasets}
\Cref{tab:discovery} shows the number of seeds in which each method recovers the true group. Our method succeeds in 40 of 45 runs, with one configuration across all point datasets, and without being told whether the group is discrete or continuous. It recovers cyclic groups of orders 4, 6 and 8, and continuous rotations in two and three dimensions.

For discrete groups our method matches or outperforms all baselines. LieGAN in its discrete setting typically learns the wrong rotation angle (e.g.\ $19^\circ$ or $30^\circ$ on Ring-8, where the true angle is $45^\circ$), making most of its samples lie outside the true group. In its continuous setting LieGAN overwhelmingly collapses to the identity for discrete groups. This is natural since LieGAN-C samples a connected group, and the identity is the only connected subgroup of the discrete groups we evaluate. LieFlow finds larger groups on every single discrete point dataset we evaluated. In every run it samples rotations, but does not restrict to the rotations of the true group. Its actions are rotations spread over all angles, so the group it finds is $SO(2)$ rather than the cyclic group. This can be seen in the histogram plotted for Ring-8 in \cref{fig:appx_points}. SymmetryGAN performs well on the discrete datasets, recovering the cyclic group in four of five seeds on each. In the remaining seed it finds the subgroup $C_2$, which the adversarial loss alone cannot distinguish from the true group (\cref{prop:tie}).

On continuous groups, our method recovers the group in every seed on Gauss-2D, Ring-$\infty$, Gauss-3D and Top-Tag. Our method recovers the stretched rotations of Ellipse in four of five seeds. It fails in three of five seeds on Sum-5D, where the learned rotation is slightly elliptical and precision falls below the cut, although its F1 curve (\cref{app:f1}) shows the samples remain close to the true group. LieGAN-C succeeds on every seed of every continuous point dataset. As would be expected, LieGAN in its discrete setting fails on every continuous dataset. LieFlow recovers Gauss-3D in every seed. It fails on the other continuous datasets. On the 2D continuous datasets it produces matrices that are not pure rotations and also stretch the data. On Sum-5D LieFlow produced rotation matrices which were not restricted to the first three axes. SymmetryGAN recovers Ring-$\infty$ and Gauss-3D in four of five seeds, and Gauss-2D in two. In the remaining seeds its rotations cover most of the group but leave small gaps. On Ellipse its rotations concentrate around a few angles, and on Sum-5D most of its samples are not symmetries of the data.

\subsection{Results on Rotated MNIST}
\label{sec:results_mnist}
\Cref{tab:discovery_images} shows results on the rotation-augmented versions of the MNIST dataset. Our method recovers $C_4$ in four of five seeds, collapsing to the identity in the fifth. It correctly discovers $C_8$ and $SO(2)$ in every seed. None of the baselines recovers the $C_4$ group for any seed. LieGAN-D learns the wrong rotation angle on MNIST-4 in every seed, and on MNIST-8 in three of five. On MNIST-$\infty$ it samples a discrete subset, and fails to cover the entire group. LieGAN-C when applied to discrete data primarily collapses to the identity, as in the case of the point datasets. It finds the correct group in all seeds for $SO(2)$. For all three datasets SGM samples rotations spread over all angles, finding $SO(2)$ in all cases (\cref{fig:appx_images}), which is correct only for the continuous dataset.

\begin{table}[t]
  \caption{Symmetry discovery results on rotated MNIST.}
  \label{tab:discovery_images}
  \vskip 0.1in
  \begin{center}
    \begin{small}
      \begin{sc}
        \setlength{\tabcolsep}{3pt}
        \begin{tabular}{llcccc}
          \toprule
          Dataset & $G$ & Ours & LieGAN-D & LieGAN-C & SGM \\
          \midrule
          MNIST-4 & $C_4$ & \res{\textbf{4/5}}{ggggi} & \res{0/5}{sssso} & \res{0/5}{iiiii} & \res{0/5}{sssss} \\
          MNIST-8 & $C_8$ & \res{\textbf{5/5}}{ggggg} & \res{2/5}{ggsoo} & \res{0/5}{ssiii} & \res{0/5}{sssss} \\
          MNIST-$\infty$ & $SO(2)$ & \res{\textbf{5/5}}{ggggg} & \res{0/5}{ooooo} & \res{\textbf{5/5}}{ggggg} & \res{\textbf{5/5}}{ggggg} \\
          \bottomrule
        \end{tabular}
      \end{sc}
    \end{small}
  \end{center}
  \vskip -0.1in
\end{table}

\newcommand{\pmi}[1]{{\scriptsize$\pm$#1}}
\newcommand{\acc}[2]{#1\ifnum#2<5\rlap{\textsuperscript{\color{gray}\normalfont(#2)}}\fi}   %
\begin{table*}[t]
  \caption{Downstream test accuracy (\%) on rotated MNIST. None uses no group, and Oracle uses the true group $G$.
    Values are the mean $\pm$ 95\% interval over the runs that did not collapse to the identity. A grey superscript gives
    the number of such runs when fewer than five, and -- means none. Bold marks the best result and underline the second best.}
  \label{tab:downstream}
  \vskip 0.1in
  \begin{center}
    \begin{small}
      \begin{sc}
        \begin{tabular}{llcccccc}
          \toprule
          Dataset & $G$ & None & Oracle & Ours & LieGAN-D & LieGAN-C & SGM \\
          \midrule
          \multicolumn{8}{l}{{\normalfont\itshape Augmentation}} \\
          MNIST-4 & $C_4$ & 38.3 & 84.5 & \acc{\textbf{83.5}\pmi{0.8}}{4} & \acc{73.0\pmi{3.3}}{5} & -- & \acc{\underline{80.3}\pmi{1.6}}{5} \\
          MNIST-8 & $C_8$ & 33.2 & 77.1 & \acc{\textbf{76.9}\pmi{1.4}}{5} & \acc{\underline{75.8}\pmi{1.9}}{5} & \acc{67.2}{2} & \acc{74.7\pmi{1.0}}{5} \\
          MNIST-$\infty$ & $SO(2)$ & 34.4 & 76.4 & \acc{\textbf{76.8}\pmi{0.8}}{5} & \acc{73.8\pmi{3.5}}{5} & \acc{\underline{76.2}\pmi{2.2}}{5} & \acc{75.8\pmi{2.4}}{5} \\
          \midrule
          \multicolumn{8}{l}{{\normalfont\itshape Group averaging}} \\
          MNIST-4 & $C_4$ & 38.3 & 86.1 & \acc{\textbf{85.0}\pmi{1.1}}{4} & \acc{76.3\pmi{6.9}}{5} & -- & \acc{\underline{82.9}\pmi{1.3}}{5} \\
          MNIST-8 & $C_8$ & 33.2 & 80.6 & \acc{\textbf{80.1}\pmi{2.8}}{5} & \acc{\underline{79.3}\pmi{2.1}}{5} & \acc{63.7}{2} & \acc{78.8\pmi{1.0}}{5} \\
          MNIST-$\infty$ & $SO(2)$ & 34.4 & 77.9 & \acc{\textbf{78.2}\pmi{1.8}}{5} & \acc{75.6\pmi{7.5}}{5} & \acc{\underline{77.9}\pmi{2.6}}{5} & \acc{\underline{77.9}\pmi{2.3}}{5} \\
          \bottomrule
        \end{tabular}
      \end{sc}
    \end{small}
  \end{center}
  \vskip -0.1in
\end{table*}

\paragraph{Downstream evaluation.} The purpose of finding the symmetries of a dataset is to build models with appropriate inductive biases which respect these symmetries. We therefore test how well the symmetries discovered by each method support the design of invariant models, on the rotation-augmented MNIST dataset. We consider a classifier trained on a dataset of 6,000 (upright) images from the MNIST training set, evaluated on a rotation-augmented version of the MNIST test dataset. Given the actions discovered by one of the symmetry discovery methods, we equip the classifier with this information in one of two ways. First, using data augmentation, where each training batch is augmented by applying elements sampled from the discovered group. Second, using group averaging. Here, the classifier's logits are averaged over sampled elements of the discovered group, in training and at test time. Data augmentation encourages the classifier to learn invariance to the group. Group averaging makes the architecture invariant to the discovered group by construction. For each method we exclude any runs which collapse to the identity, since such collapse is easy to detect without knowledge of the ground truth symmetry. \Cref{tab:downstream} shows the test accuracy for the classifier symmetrised using the actions discovered by each method, in both augmentation and group averaging. The number of non-identity runs over which averages are reported is shown below each cell. The actions discovered by our method give the highest accuracy in all six settings. On MNIST-4 and MNIST-8 our method is within about one point of training with the true group, and on continuous rotation it matches it for both symmetrisation techniques.

\subsection{Ablation}
Our method trains with a loss that differs from the standard adversarial loss in multiple respects. \Cref{sec:method} gave a reason for each change, and we test these reasons here with an ablation study. \Cref{tab:ablation} removes one component at a time, on one discrete and one continuous dataset for both points and images.

We first remove the quantiser, so that each coefficient $t_i$ is the uniform draw $r_i$ itself, with no step or sharpness to learn. We find that this largely preserves performance on the datasets with continuous symmetries, but fails on every seed of the discrete ones. This is in line with expectations, as without the quantiser the sampled transformations always form a continuous set. The only continuous subgroup of a cyclic group is the identity, so the method either collapses to the identity or spreads its samples over all angles and finds $SO(2)$.

We then remove the push term. Nearly every run collapses to the identity, and the few that do not stay very close to it. This too matches expectations, as the identity is a trivial minimum of the adversarial loss (\cref{prop:tie}). Finally, we keep the push but remove the gate term, which disables the push once the discriminator accepts the transformed data. Without the gate the push acts with its full weight until it decays. On Ring-8 and on MNIST-8, the step moves past $45^\circ$ and settles at $135^\circ$, and the samples only partly cover the group. On Ring-$\infty$, the generator finds the rotation group, but without the gate the push stays on and keeps rewarding larger displacements. Once the step reaches $180^\circ$, no rotation moves the points further, so the push adds a small rescaling to the generator, which the discriminator only weakly penalises. Rescaling is not a symmetry of Ring-$\infty$, and about half of the sampled transformations then fall outside the $\varepsilon$ tolerance. On MNIST-$\infty$ removing the gate does no harm, likely due to the discriminator penalising rescaling, balancing the push objective.

\providecommand{\hd}[2]{\begin{tabular}[b]{@{}c@{}}#1\\#2\end{tabular}}
\begin{table}[t]
  \caption{Ablation: successes over five seeds, scored as in \cref{tab:discovery}. Each row removes one component.
    Squares as in \cref{tab:discovery}.}
  \label{tab:ablation}
  \vskip 0.1in
  \begin{center}
    \begin{small}
      \begin{sc}
        \setlength{\tabcolsep}{2.5pt}
        \begin{tabular}{@{}lcccc@{}}
          \toprule
          Variant & \hd{Ring-8}{$C_8$} & \hd{Ring-$\infty$}{$SO(2)$} & \hd{MNIST-8}{$C_8$} & \hd{MNIST-$\infty$}{$SO(2)$} \\
          \midrule
          Ours & \res{\textbf{5/5}}{ggggg} & \res{\textbf{5/5}}{ggggg} & \res{\textbf{5/5}}{ggggg} & \res{\textbf{5/5}}{ggggg} \\
          $-$ quantiser & \res{0/5}{sssii} & \res{4/5}{ggggi} & \res{0/5}{sssss} & \res{\textbf{5/5}}{ggggg} \\
          $-$ push & \res{0/5}{iiiii} & \res{0/5}{iiioo} & \res{0/5}{iiiii} & \res{0/5}{iiiii} \\
          $-$ gate & \res{0/5}{sssss} & \res{0/5}{ooooo} & \res{0/5}{sssss} & \res{\textbf{5/5}}{ggggg} \\
          \bottomrule
        \end{tabular}
      \end{sc}
    \end{small}
  \end{center}
  \vskip -0.1in
\end{table}

\section{Conclusion}
\label{sec:conclusion}
Here we have presented a unified adversarial method for discovering the generators of both discrete and continuous symmetry groups from data, without prior knowledge of the particular symmetry regime. By passing uniform Lie algebra coefficients through a learned soft quantiser, our parameterisation can smoothly interpolate between continuous intervals and discrete grids. Further, we showed that the standard adversarial objective is equally minimised by every subgroup of the true symmetry group, including the trivial identity, and introduced a discriminator-gated push term that escapes the identity, while switching off at the first accepted symmetry, thus steering training toward the full group. Using a single configuration across regimes per data type, our method recovers cyclic groups ($C_4, C_6, C_8$), continuous rotations ($SO(2)$ and conjugated variants), and the non-compact Lorentz group ($SO^+(1,3)$) across point clouds, particle physics data, and rotated images. On rotated MNIST, the discovered symmetries yield invariant classifiers, via both data augmentation and group averaging, that outperform all baselines and approach oracle accuracy.

Several avenues remain for future work. Because our parameterisation relies on the matrix exponential, it is restricted to transformations in the identity component and cannot directly capture disconnected symmetries such as reflections. While each generator channel already carries its own sharpness parameter, systematically evaluating mixed products of discrete and continuous symmetries across multiple channels is an important next step. Finally, combining our quantised parameterisation with latent-space autoencoders and applying it to scientific datasets whose symmetries are unknown may give new, powerful methods for automated discovery, for example in condensed matter systems with emergent continuous symmetries.

\section*{AI Disclosure Statement}
The assistance of a large language model was used for implementing the described method, running experiments and baselines, formatting \LaTeX, and writing the scripts that produced the figures in this paper.

The idea for the paper, research direction, method design and choice of experiments were set by the authors. The authors checked all results, proofs, and text, and take full responsibility for the content of the paper.

\section*{Impact Statement}
This paper presents work whose goal is to advance the field of machine learning. There are many potential societal consequences of our work, none of which we feel must be specifically highlighted here.

\bibliography{refs}
\bibliographystyle{plainnat}

\newpage
\appendix
\onecolumn

\section{Formal Statements and Proofs}
\label{app:proofs}
Let $p$ be a probability distribution on $\mathbb{R}^d$, the data distribution. A matrix $g \in \mathrm{GL}(d)$ acts on $\mathbb{R}^d$ by $x \mapsto gx$, and is a \emph{symmetry} of $p$ if $gx \overset{d}{=} x$ for $x \sim p$, that is, if $gx$ has distribution $p$ whenever $x$ does. The \emph{symmetry group} of $p$ is
\[
  G = \{ g \in \mathrm{GL}(d) : gx \overset{d}{=} x \text{ for } x \sim p \}.
\]
It is a subgroup of $\mathrm{GL}(d)$: it contains $I$, and if $g, h \in G$ then $ghx \overset{d}{=} hx \overset{d}{=} x$ and $g^{-1}x \overset{d}{=} g^{-1}gx = x$. For labelled data, $p$ is the joint distribution of $(x, y)$ on $\mathbb{R}^d \times \mathcal{Y}$, and we consider the invariant setting: $g$ is a symmetry if $(gx, y) \overset{d}{=} (x, y)$, and $D$ takes the pair $(x, y)$ as input. For $h \in \mathrm{GL}(d)$, we write $\langle h \rangle = \{h^k : k \in \mathbb{Z}\}$ for the cyclic group generated by $h$. We write $H \le K$ when $H$ is a subgroup of $K$.

\noindent\textbf{\Cref{prop:tie} (formal).} Let $G \le \mathrm{GL}(d)$ be the symmetry group of $p$, let $V$ be as in \cref{eq:advloss}, and let $\mu^*$ be a probability measure with $\operatorname{supp}(\mu^*) = G$. Then for every discriminator $D : \mathbb{R}^d \to (0, 1)$ and every probability measure $\mu$ with $\operatorname{supp}(\mu) \subseteq G$, we have that $V(\mu, D) = V(\mu^*, D)$.
\begin{proof}
  Let $\operatorname{supp}(\mu) \subseteq G$, and let $x \sim p$ and $\hat g \sim \mu$ be independent. By definition,
  \begin{align}
    V(\mu, D) &= \operatorname*{\mathbb{E}}_{x \sim p}\log D(x) + \operatorname*{\mathbb{E}}_{\substack{x \sim p\\ \hat g \sim \mu}}\log\left(1 - D(\hat g x)\right).
    \intertext{Since $gx \overset{d}{=} x$ for every $g \in G$, and $\hat g$ is independent of $x$, we have $\hat g x \overset{d}{=} x$. Hence}
    V(\mu, D) &=\operatorname*{\mathbb{E}}_{x \sim p}\log D(x) + \operatorname*{\mathbb{E}}_{x \sim p}\log\left(1 - D(x)\right),
  \end{align}
  which is the same for every $\mu$ with $\operatorname{supp}(\mu) \subseteq G$.
  Since $\operatorname{supp}(\mu^*) = G$, we have
  \begin{align}
    V(\mu, D) = V(\mu^*, D).
  \end{align}
\end{proof}

\noindent\textbf{\Cref{prop:first} (formal).} Let $G \le \mathrm{GL}(d)$ be a group, let $L \in \mathbb{R}^{d \times d}$, and let $\tau_0 = \min\{\tau > 0 : \exp(\tau L) \in G\}$, assuming the minimum exists. Then for every $\tau \in \mathbb{R}$ with $\exp(\tau L) \in G$, we have that $\langle \exp(\tau L) \rangle \le \langle \exp(\tau_0 L) \rangle$.
\begin{proof}
  Let $\tau \in \mathbb{R}$ with $\exp(\tau L) \in G$, and write $\tau = k\tau_0 + r$ with $k \in \mathbb{Z}$ and $0 \le r < \tau_0$. Then
  \begin{align}
    \exp(rL) = \exp\left((\tau - k\tau_0)L\right) = \exp(\tau L)\exp(\tau_0 L)^{-k}.
  \end{align}
  Since both terms in the final expression are integer powers of elements of $G$, $\exp(rL) \in G$, and as $0 \le r < \tau_0$, minimality of $\tau_0$ gives $r = 0$. Hence
  \begin{align}
    \exp(\tau L) = \exp(\tau_0 L)^k,
  \end{align}
  which lies in $\langle \exp(\tau_0 L) \rangle$. Since $\langle \exp(\tau_0 L) \rangle$ is a group, it also contains every power of $\exp(\tau L)$, giving
  \begin{align}
    \langle \exp(\tau L) \rangle \le \langle \exp(\tau_0 L) \rangle.
  \end{align}
\end{proof}

The corollary in \cref{sec:method} is \cref{prop:first} with $G$ the symmetry group of $p$ and $L = \widehat L$.

\FloatBarrier

\section{Experimental Details}
\label{app:implementation}

\subsection{Hyperparameters}
\Cref{tab:hparams} lists all the hyperparameters used in our method for all experiments. All point datasets share one setting, except that Top-Tag uses more generators ($C = 7$), with weight of the decorrelation term $\eta = 0.1$. All experiments on image datasets share the single hyperparameter set described in the table. Every run uses five seeds, the results from each of which are reported in \cref{sec:results}. On images, the gate warm-up in \cref{tab:hparams} holds the gate open early in training, so that the push acts before the discriminator has learned to reject transformed images.

\paragraph{Image pipeline.} Rotating an image requires resampling it on the pixel grid, which induces a blur. Applying a candidate group action on a rotated MNIST image thus blurs it more than the data images. The discriminator in adversarial methods like ours and LieGAN can use the difference in blur to tell apart original and transformed images, regardless of the quality of the generator. We remove this cue by also applying a random fixed transformation $j$ to the data images, so that real and transformed images have approximately equal blur.

The discriminator sees each data image $x$ as $jx$, and each transformed image as $(j\hat g) x$ composed into a single resampling. Here $j$ is drawn once per run, in the same way as our generator's initial step $\exp(\tau_i \widehat L_i)$ (\cref{sec:method}). It is a small random transformation, and real and transformed images are similarly blurred. Since $j$ is fixed and invertible, $j\hat g x$ is distributed as $jx$ exactly when $\hat g x$ is distributed as $x$, so the symmetries that minimise the adversarial loss are unchanged. For our method and LieGAN the discriminators see a $2 \times 2$ average-pooled view of each image with added Gaussian noise, which hides any remaining interpolation artefacts.

\begin{table}[h]
  \caption{Settings and hyperparameters for our method.}
  \label{tab:hparams}
  \centering
  \small
  \begin{tabular}{@{}p{0.19\textwidth}p{0.37\textwidth}p{0.37\textwidth}@{}}
    \toprule
    Setting & Point data & Rotated MNIST \\
    \midrule
    \multicolumn{3}{l}{\itshape Data and training} \\
    Training samples & 20{,}000 & 6{,}000 digits (rotations redrawn per batch) \\
    Batch size & 64 & 64 \\
    Epochs & 400 & 900 \\
    Generators $C$ & 1 (Top-Tag: 7) & 1 \\
    \midrule
    \multicolumn{3}{l}{\itshape Generator and quantiser} \\
    Generator action & linear on $\mathbb{R}^d$ & affine on pixel coordinates ($3 \times 3$) \\
    Initial generator & i.i.d.\ Gaussian, $\lVert \widehat L_i \rVert_F = 0.1$ & same \\
    Sampling range $M$ & 10 & 10 \\
    Initial step $\tau_i$ & $0.2M$ & $0.2M$ \\
    Initial sharpness $\alpha_i$ & 8 & 8 \\
    Sharpness penalty $\beta$ & $5 \times 10^{-3}$ & $5 \times 10^{-3}$ \\
    \midrule
    \multicolumn{3}{l}{\itshape Push and gate} \\
    Push weight $\lambda_t$ & $\lambda_0 = 15$, decays linearly to floor $\lambda_0/10$ at epoch 180, then constant & same, decaying to floor at epoch 248 \\
    Gate warm-up & none & $\gamma_t = \max(\gamma, 1 - t/80)$ \\
    \midrule
    \multicolumn{3}{l}{\itshape Discriminator} \\
    Architecture & MLP, $2 \times 512$ hidden, LeakyReLU (0.2) & same, on a $2 \times 2$ average-pooled image \\
    Input & data (and label, if any) & image through the fixed resampling $j$ (above), instance noise $\sigma = 0.1$ \\
    \midrule
    \multicolumn{3}{l}{\itshape Optimisation} \\
    Generator optimiser & Adam, betas $(0.5, 0.999)$, lr $5 \times 10^{-5}$ ($\widehat L_i$, $\tau_i$), $2 \times 10^{-4}$ ($\alpha_i$) & same \\
    Discriminator optimiser & Adam, lr $10^{-3}$ & same \\
    \bottomrule
  \end{tabular}
\end{table}

\subsection{Baseline Settings}
\label{app:baselines}
\Cref{tab:baselinegrid} shows the hyperparameter grid for each baseline method. We evaluate each method across its grid on each dataset, and keep the best performing hyperparameters per dataset, chosen by the number of successes counted the same way as in \cref{tab:discovery,tab:discovery_images}, breaking ties by mean F1 AUC.

\begin{table}[h]
  \caption{Hyperparameter grids for the baselines.}
  \label{tab:baselinegrid}
  \centering
  \small
  \begin{tabular}{@{}p{0.13\textwidth}p{0.27\textwidth}p{0.53\textwidth}@{}}
    \toprule
    Method & Datasets & Grid \\
    \midrule
    LieGAN-D & all discrete & Four settings: the paper's default (regulariser weight $w = 10^{-2}$, $\mathrm{lr}_D = 2{\times}10^{-4}$, $\mathrm{lr}_G = 10^{-3}$), with one value changed each run: $w = 1$, $w = 0.1$, or $\mathrm{lr}_D = 10^{-3}$. On MNIST, additionally the setting of the authors' README (Fourier regulariser with $w = 0.1$, $\mathrm{lr}_G = 2{\times}10^{-4}$, $\mathrm{lr}_D = 2{\times}10^{-4}$, convolutional discriminator without instance noise). \\
    \midrule
    LieGAN-C & all continuous & As LieGAN-D. \\
    \midrule
    SymmetryGAN & all discrete point sets & Cyclic-term weight $w \in \{0.01, 0.1, 1\}$. Order $q$ is set to the true order. \\
                & all continuous point sets & Number of initialisations $K \in \{50, 1000\}$. \\
    \midrule
    LieFlow & all point sets & Time sampling: power or uniform. Fixed: the hypothesis group, $SO(2)$ on Ring-8, Ring-6 and Grid-5, $\mathrm{GL}^+(2)$ on Gauss-2D, Ring-$\infty$ and Ellipse, $SO(3)$ on Gauss-3D, $SO(5)$ on Sum-5D. \\
    \midrule
    SGM & MNIST & Only the authors' tuned MNIST configuration. \\
    \bottomrule
  \end{tabular}
\end{table}

\subsection{Sampled Transformations}
\label{app:sampling}
Each method is scored on 1,024 matrices sampled from each run. Our method and LieGAN learn generator matrices and a distribution over their coefficients. A sample here is the matrix exponential of a sampled combination of the generators. SymmetryGAN learns one affine map per run. On discrete datasets we take powers of its linear part up to the given order, and on continuous datasets we take the linear parts learned from $K$ training runs with random initialisations (\cref{tab:baselinegrid}). LieFlow learns a distribution over matrices in a given matrix group, and we use its sampled matrices directly. On Gauss-2D and Ring-$\infty$ we instead take the rotation by the angle each sample moves a data point. SGM learns, for each image, an affine map to an upright prototype, and a distribution over affine maps of the prototype. We compose the map to the prototype with a sampled map from it, and keep the rotation part of the result. On Gauss-3D, every method's samples are replaced by the rotation about the $x_3$ axis that each applies to a data point.

\subsection{Downstream Evaluation}
\label{app:downstream}
For the downstream usage of discovered symmetries in designing invariant classifiers in \cref{sec:results_mnist}, we use the settings described below. The classifier is a small CNN: two $3 \times 3$ convolutional layers with 32 and 64 channels respectively, with ReLU nonlinearity and $2 \times 2$ max pooling, then a hidden layer of 128 units. It is trained for 10 epochs with Adam (learning rate $10^{-3}$, batch size 128) on the 6,000 upright training digits at $14 \times 14$ resolution. The test set is the 10,000 MNIST test digits, each transformed by one element drawn from the true group. Each discovery run is represented by its 1,024 sampled transformations (\cref{app:sampling}). For augmentation, each training image is transformed by an element drawn from these. For group averaging, the logits are averaged over 4 drawn elements per image in training and 16 at test time. None is the non-invariant model with no transformations, and Oracle uses elements of the true group. One classifier is trained per discovery run, seeded by the run's seed, and None and Oracle use five seeds. Intervals are Student-$t$ 95\% intervals over runs.

\FloatBarrier

\section{Dataset Visualisation}
\label{app:datasets}
\begin{figure}[h]
  \centering
  \includegraphics[width=\textwidth]{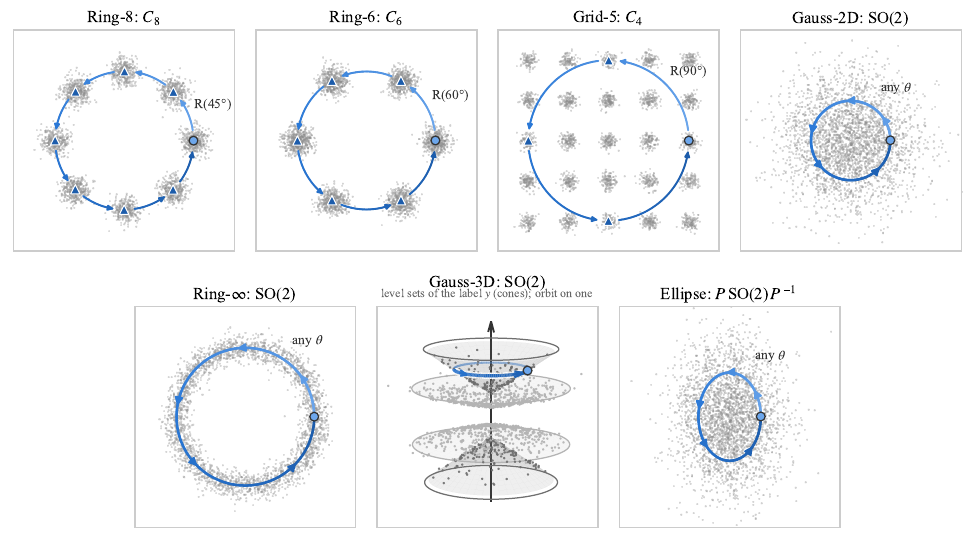}
  \caption{Point datasets and their symmetry groups. For each, one data point (circle) is transformed by the action of a group. For discrete groups the point is transformed to triangles. For continuous groups the point is moved along a line representing the group orbit. For Gauss-3D, the cones are four level sets of the label $y$, opening upward for $y > 0$ and downward for $y < 0$, with the data points near each in the same shade. The orbit is a circle about the vertical axis ($x_3$) on one cone.}
  \label{fig:datasets}
\end{figure}

\Cref{fig:datasets} plots the point datasets of \cref{sec:setup}, with the action of their symmetry groups.

\FloatBarrier

\section{Additional Results}
\label{app:results}

\subsection{Sampled Transformations}
\label{app:samples}
\begin{figure}[p]
  \centering
  \includegraphics[width=\textwidth]{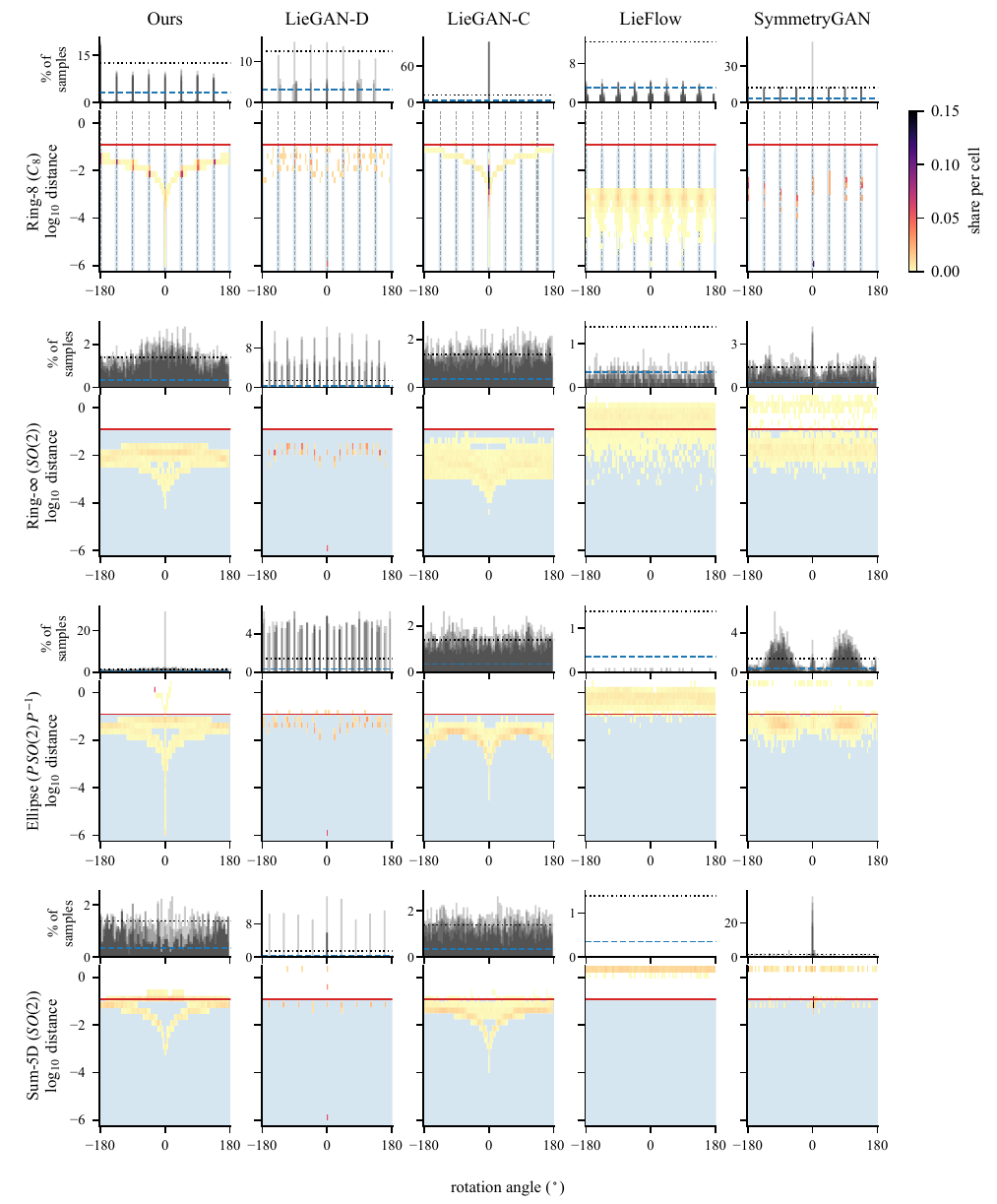}
  \caption{Sampled transformations on four rows of \cref{tab:discovery}, with five seeds per method overlaid (\cref{app:samples}).
    In the top strips, the dotted line is the share each element would receive under uniform sampling of the true group, and the dashed line is the coverage threshold.
    Samples above the red line, at tolerance $\varepsilon$, are not rotations.
    Ellipse and Sum-5D are read in the frame where the true group is a rotation, and samples near a reflection symmetry are set aside.}
  \label{fig:appx_points}
\end{figure}

\begin{figure}[t]
  \centering
  \includegraphics[width=\textwidth]{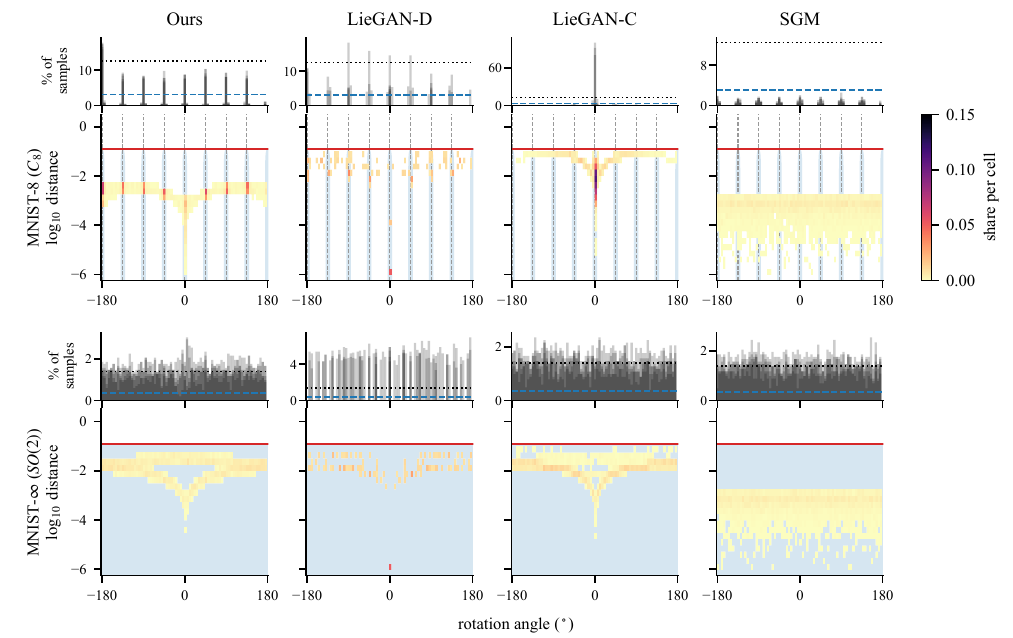}
  \caption{As \cref{fig:appx_points}, for the two rotated MNIST rows with $C_8$ and $SO(2)$ symmetry.}
  \label{fig:appx_images}
\end{figure}

\Cref{fig:appx_points,fig:appx_images} show the transformations sampled by each method, for six rows of \cref{tab:discovery,tab:discovery_images}. On each cell of these plots, the grey plot represents a histogram over rotation angles in range $(-180^\circ, 180^\circ)$, counting only samples within $\varepsilon$ of the true group. The lower plot in each cell shares the same x-axis, but additionally plots on the y-axis the (log-scaled) Frobenius distance between a sample and the nearest rotation matrix. The light-blue shaded regions indicate samples within tolerance of the true group, by the $\varepsilon$ tolerance of \cref{sec:metrics}. For discrete groups, valid regions are thin vertical lines centred at group-action-aligned angles, thresholded at error $\varepsilon$, so each band spans at most $5^\circ$ either side of an element. For continuous groups ($SO(2)$), rotation by any angle counts as a success, and the matrix must simply be within distance $\varepsilon$ of a rotation matrix.

\FloatBarrier

\subsection{F1 against Tolerance}
\label{app:f1}
\begin{figure}[p]
  \centering
  \includegraphics[width=\textwidth]{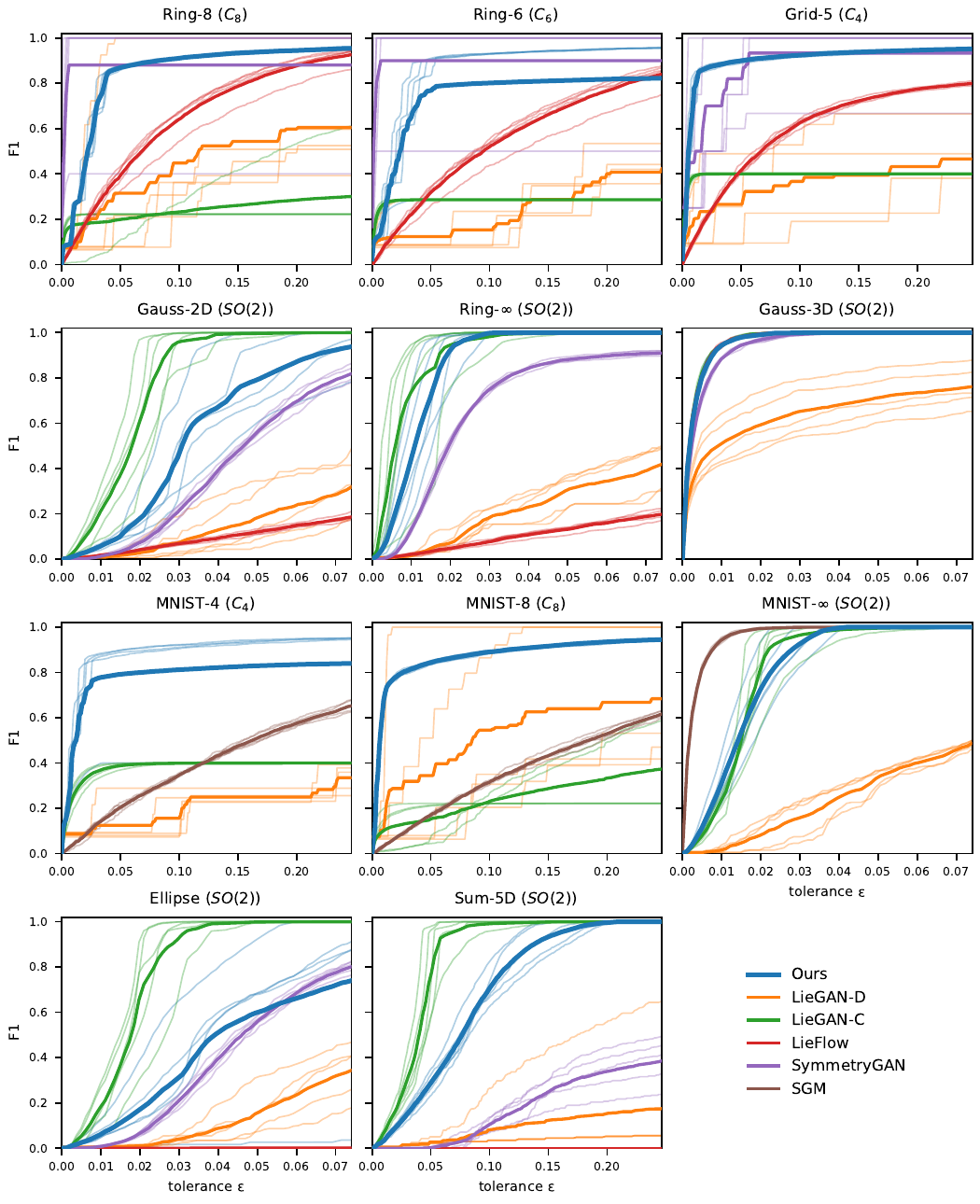}
  \caption{F1 against tolerance $\varepsilon$ for each row of \cref{tab:discovery,tab:discovery_images} except Top-Tag. Thin lines: seeds; thick line: mean over seeds. Panels for continuous groups, except Sum-5D, show $\varepsilon$ up to $3^\circ$ ($\approx 0.07$). Ellipse and Sum-5D datasets are read in the frame where the true group is a rotation.}
  \label{fig:f1}
\end{figure}

The success rule in \cref{tab:discovery} fixes the tolerance $\varepsilon$ at the distance between rotations $5^\circ$ apart ($\approx 0.12$) and the precision cutoff at $0.8$. \Cref{fig:f1} has a threshold-free presentation of the results. At each tolerance $\varepsilon$, precision is the share of samples within $\varepsilon$ of an element of the true group, and recall is the share of true elements with a sample within $\varepsilon$; for continuous groups, the true elements are a $1^\circ$ grid. We report the F1 score for each seed, for $\varepsilon$ up to the distance between rotations $10^\circ$ apart ($\approx 0.25$). Top-Tag is scored on its learned span and is not shown.

\FloatBarrier

\section{Loss Landscape over Rotation and Stretch}
\label{app:landscape2d}
\begin{figure}[h]
  \centering
  \includegraphics[width=\textwidth]{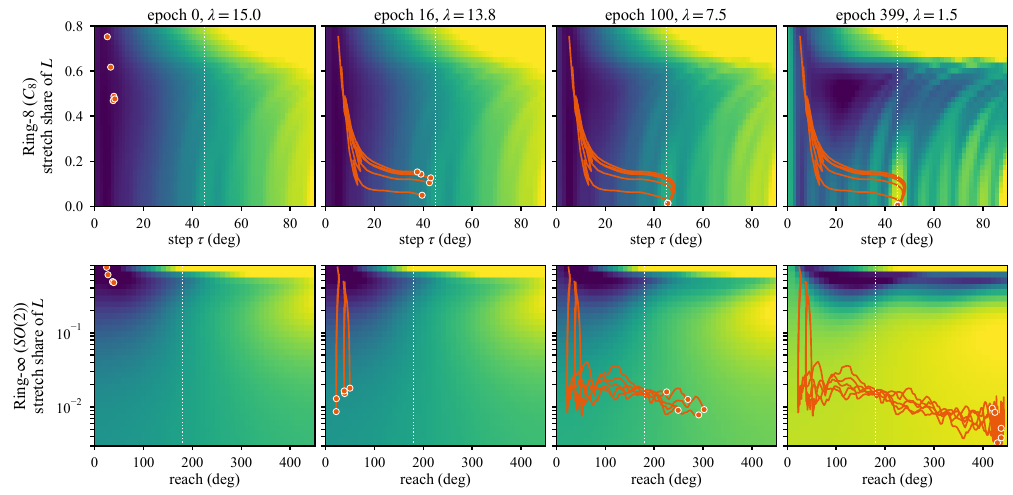}
  \caption{Real training runs on the landscape of \cref{fig:dynamics}, extended to two dimensions (axes as in \cref{app:landscape2d}).
    Colour is the adversarial loss for an optimal discriminator plus the push term (approximated by a potential), rescaled per panel with yellow low.
    Orange lines are the five \cref{tab:discovery} runs up to the epoch shown. Dotted lines mark $45^\circ$ ($C_8$) and $180^\circ$.}
  \label{fig:landscape2d}
\end{figure}

\Cref{fig:dynamics} presented a conceptual picture of how the push term changes the loss landscape and affects training. It moves a single step by Adam on the landscape of \cref{fig:landscape}, with the generator fixed to a pure rotation. In \cref{fig:landscape2d} we plot the real training trajectories of the five \cref{tab:discovery} runs on Ring-8 and Ring-$\infty$. A learned generator is a general linear map and contains non-rotation components. We therefore plot a generator on two axes. The x-axis plots the rotation angle of one step of $\widehat L$ on Ring-8, and the largest rotation angle it samples on Ring-$\infty$. The y-axis plots the share of $\widehat L$ that is not a rotation.

In the background we plot our modified loss for an optimal discriminator, which includes the adversarial loss, together with the push term at each epoch. We observe that the loss landscape is initially dominated by the push term, which gradually gives way to the underlying adversarial term. Along the x-axis floor at later epochs, the loss landscape cross-section drawn in \cref{fig:landscape} can be observed, with equal minima at $0^\circ$, $45^\circ$ and $90^\circ$, and shallower minima in between.

The runs shed most of their stretch early in training and then move along the rotation axis, so the one-dimensional picture of \cref{fig:dynamics} holds for most of training. On Ring-8 every run stops at the first symmetric step, $45^\circ$. On Ring-$\infty$ the largest sampled rotation angle keeps growing past $180^\circ$, where every angle is covered.

\end{document}